\documentclass[10pt,twocolumn,letterpaper]{article}
\usepackage[T1]{fontenc}

\usepackage[pagenumbers]{cvpr} 
\usepackage{comment}

\usepackage{booktabs,multirow,graphicx,amssymb,xcolor}
\definecolor{cvprblue}{rgb}{0.21,0.49,0.74}
\usepackage[pagebackref,breaklinks,colorlinks,allcolors=cvprblue,hypertexnames=false]{hyperref}

\newif\ifpapercheck
\paperchecktrue
\definecolor{papercheckred}{rgb}{0.85,0,0}

\newcommand{\cmark}{\textcolor{green!50!black}{$\checkmark$}}
\newcommand{\xmark}{\textcolor{gray}{$\times$}}

\newcommand{\methodname}{FAM-VAD}

\def\confName{CVPR}
\def\confYear{2027}

\title{Marginalizing Temporal Answers\\
for Training-Free Video Anomaly Detection}

\author{Inpyo Song\\
SungKyunKwan University\\
{\tt\small songinpyo@skku.edu}
\and
Jangwon Lee\\
SungKyunKwan University\\
{\tt\small leejang@skku.edu}
}

\begin{document}
\maketitle

\begin{abstract}
Training-free video anomaly detection uses pretrained models to locate abnormal events without task-specific training.
Existing approaches commonly use vision-language models (VLMs) to assess whether individual temporal windows contain anomalies.
Instead, we consider a longer clip as a whole and ask when an anomaly occurs within it.
Since multiple interval answers may describe the same event with different boundaries,
we introduce Framewise Answer Marginalization for Video Anomaly Detection (\methodname{}),
which combines the VLM's support for these answers into framewise anomaly scores.
We normalize complete-answer likelihoods over candidate intervals and a no-event answer to obtain a probability distribution.
Each frame then receives the total probability of the intervals that contain it.
Tree attention shares computation across candidate answers, allowing them to be evaluated efficiently with one frozen VLM and no auxiliary models.
Experiments on UCF-Crime, MSAD, and XD-Violence show competitive detection accuracy and the best within-video frame ranking among the compared methods on all three datasets.
\methodname{} also leads the compared methods in evaluations with multiple temporal annotations.
On MSAD, \methodname{} improves AUROC over the best-performing baseline by $3.3$ points while processing the measured videos $38.2\times$ faster.
\end{abstract}

\begin{figure}[!t]
\centering
\includegraphics[width=\linewidth]{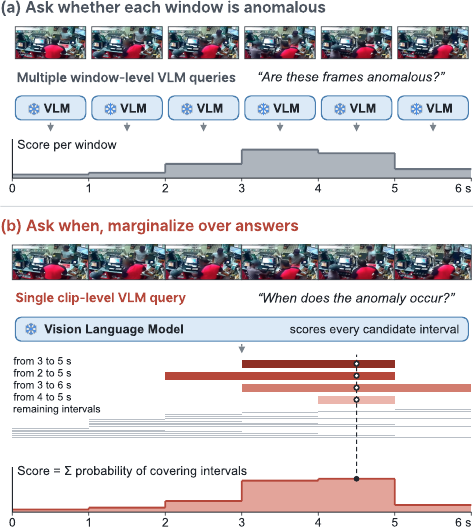}
\caption{
From window scores to framewise answer marginalization.
(a) Repeated window evaluations produce a sequence of local anomaly scores.
(b) \methodname{} evaluates candidate interval answers within a longer clip
and obtains a framewise score by summing the probabilities of the intervals that contain that frame.
This combines support from answers with different boundaries.
}
\label{fig:concept}
\end{figure}

\section{Introduction}
\label{sec:introduction}

Video anomaly detection (VAD) focuses on detecting and temporally
localizing abnormal events in videos~\cite{sultani2018real,wu2020not}.
Conventional methods learn normal or anomalous
patterns from training videos
to address this task~\cite{liu2018future,zhu2024advancing}.
More recently, training-free approaches have used pretrained
vision-language models (VLMs) to detect anomalies
without task-specific training on VAD data~\cite{zanella2024harnessing,shao2025eventvad,lim2026corevad,song2026vlm}.
A common strategy in these training-free approaches is to assign
an anomaly score to each predefined temporal window, as illustrated in
Figure~\ref{fig:concept}-(a).
Repeating this judgment as the window moves across the video produces
the full score sequence.

As illustrated in Figure~\ref{fig:concept}-(b), we instead consider a longer clip
as a whole and ask the VLM when an anomaly occurs within it.
We use temporal intervals with start and end times as candidate answers.
Each interval answer identifies the frames that may contain the event. 
Its likelihood therefore provides support for those frames.
To combine the VLM's support for these answers into framewise anomaly scores,
we introduce Framewise Answer Marginalization for Video Anomaly Detection (\methodname{}).
For each clip, we first enumerate candidate intervals on its time grid and
include a no-event answer.
We then normalize the VLM's complete-answer likelihoods over these candidate
answers to obtain an answer distribution.
Finally, for each frame, we marginalize over the candidate answers by summing
the probabilities of the intervals that contain it.
%
%
As shown in Figure~\ref{fig:concept}-(b),
a frame receives support from every candidate interval that covers it,
even when the intervals have different boundaries.
We thus obtain scores throughout the clip from the answer distribution
without selecting a single interval prediction.

Computing this distribution involves scoring many related answers.
Evaluating them separately repeats computation because all candidates
share the same video and question, and many begin with the same tokens.
We process the video and question once, then organize the candidate
answers into a tree that shares their common prefixes.
After prompt processing,
tree attention evaluates the candidate branches in parallel in one forward pass
while preserving each answer’s context.
This shared computation makes the distribution over all candidate answers
practical to evaluate with one frozen VLM and its existing output head,
without auxiliary pretrained models.

\begin{figure}[!t]
\centering
\includegraphics[width=\linewidth]{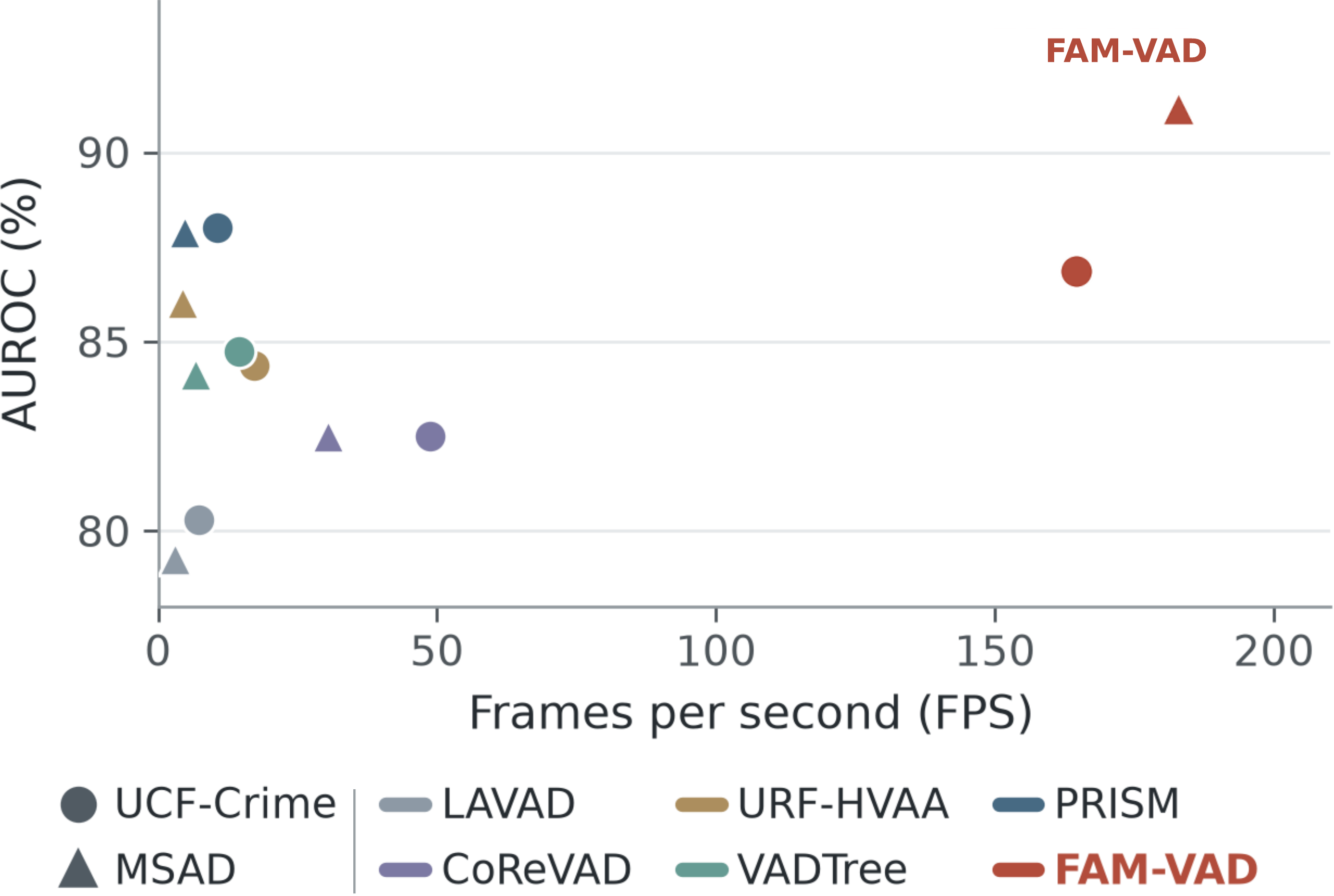}
\caption{
Detection accuracy vs. processing speed.
Circles and triangles denote results on UCF-Crime and MSAD, respectively.
Higher and farther right mean better AUROC and speed.
}
\label{fig:cost}
\end{figure}

We evaluate this approach on UCF-Crime, MSAD, and XD-Violence.
On MSAD, FAM-VAD exceeds the strongest baseline\cite{chenprism}
by 3.3 AUROC points and is $38.2\times$ faster on the measured videos (Figure~\ref{fig:cost}).
On UCF-Crime, it maintains competitive accuracy and is $15.6\times$ faster than the same baseline on the measured videos.
These timing comparisons use six videos per dataset.
\methodname{} also has the highest throughput among the compared training-free methods on these videos.
Its frame scores lead the compared methods in within-video ranking
across all three benchmarks and in evaluation with multiple temporal
annotations on UCF-Crime and MSAD.

Our main contributions are:
\begin{itemize}[leftmargin=*,itemsep=5pt,topsep=0pt]
    \item We obtain frame anomaly scores from the likelihoods of
    complete temporal answers within a clip, 
    combining support for alternative boundaries through marginalization.

    \item We efficiently evaluate all candidate answers using shared-prefix tree attention with a single frozen VLM, without auxiliary models.

    \item We demonstrate competitive detection accuracy and substantial speedups, with leading results in within-video evaluation and under multiple temporal annotations.
\end{itemize}

\begin{figure*}[t]
\centering
\includegraphics[width=\textwidth]{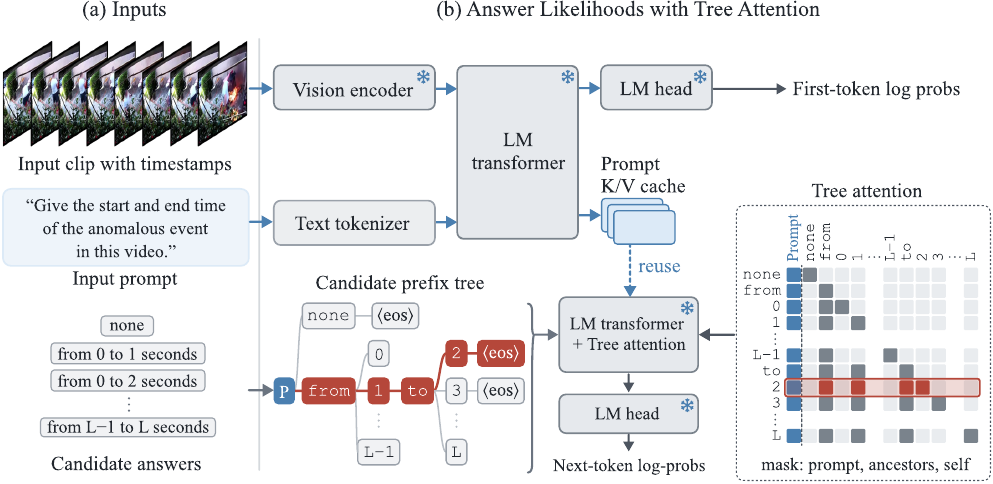}
\caption{Scoring temporal answers with one frozen VLM.
(a) A timestamped clip, a question, and candidate answers form the inputs.
(b) Prompt processing supplies first-token log-probabilities and a K/V cache.
Tree attention reuses this cache to score subsequent tokens with the same
LM transformer and LM head.
Summing token log-probabilities along each answer path gives its
complete-answer log-likelihood $\ell_c(h)$.
The tree and mask expand the branch starting at one second, with
\texttt{seconds} and finer tokenization details omitted.
P denotes the full prompt $x_c$. Mask rows are queries and columns are keys.}
\label{fig:method}
\end{figure*}

\section{Related Work}
\label{sec:related_work}

\subsection{Video Anomaly Detection}
A common VAD paradigm learns patterns from normal training videos.
Examples use reconstruction or prediction~\cite{hasan2016learning,liu2018future,liu2021hybrid},
memory models~\cite{gong2019memorizing,park2020learning}, and object-level
representations~\cite{georgescu2021anomaly,song2026bounding}.
Weakly supervised methods instead use video-level anomaly
labels~\cite{sultani2018real,tian2021weakly,chen2023mgfn,song2025anomaly}.
They identify anomalous segments through refined
supervision~\cite{zhong2019graph,feng2021mist,zhang2023completeness},
discriminative features~\cite{zhou2024batchnorm}, and temporal
relationships~\cite{majhi2024oectst}.
Semantic features and prompts~\cite{joo2023clip,wu2024vadclip,wu2024weakly,chen2024prompt},
along with generated explanations~\cite{huang2025exvad}, further support this learning.
These methods use VAD training data to map visual evidence to anomaly scores.

\subsection{Training-free Video Anomaly Detection}
Training-free VAD uses pretrained vision-language
knowledge~\cite{radford2021learning,li2023blip2,liu2024improved} to assess
events without updating model parameters on VAD training data.
Language provides a way to express normal and anomalous behavior,
through event descriptions or rules inferred from normal reference
observations~\cite{chenprism,yang2025follow}.
Visual-text similarity and generated descriptions then connect the
observed video to these semantic judgments
\cite{chenprism,zanella2024harnessing,lin2026unified}.
Temporal context extends the judgment beyond isolated observations
by relating them to surrounding events
\cite{shao2025eventvad,li2026vadtree,lim2026corevad,yang2025monitor}.

\methodname{} instead uses the likelihoods of complete temporal answers within a clip
to obtain both event confidence and framewise anomaly scores
from the original output head of one frozen VLM.
The clip's time grid fixes the candidate set, and marginalization retains
support from alternative event locations without generating or refining
a language response.

\section{Method}
\label{sec:method}

\methodname{} asks a frozen VLM when an anomaly occurs in a video clip.
Rather than generate one answer, we score a finite set of temporal
answers and combine their probabilities into framewise anomaly scores.
Figure~\ref{fig:method} shows how a shared prompt and a prefix tree let
us score these answers efficiently with the VLM's existing components.

\subsection{Inputs and Candidate Answers}
\label{sec:input}

Let a video contain frames at times $t_1,\ldots,t_N$.
Our goal is to assign an anomaly score $S(t_n)$ to each frame.
We process the video in overlapping clips of $L$ seconds, using
$L=32$ and a 16-second stride by default.
The final clip ends at the end of the video, and a video shorter than
$L$ forms one clip of its actual duration.
This offline setting allows a frame to use later observations in its clip.

We uniformly sample 32 RGB frames from each clip $c$ and attach
timestamps relative to its start.
We ask the VLM to identify an unusual harmful action or an ongoing
dangerous state, such as an active fire, and report its start and end
times in whole seconds.
The answer is \texttt{none} if no such event occurs.
These frames and the question form the video and text inputs in
Figure~\ref{fig:method}(a).
The vision encoder maps the frames to visual tokens, which together
with the tokenized timestamps, question, and assistant header form
the prompt $x_c$.
Supplementary Sec.~\ref{sec:supp_implementation} gives the complete prompt.

This answer format lets us enumerate the possible responses directly
from the clip's time axis.
Let $d_c\leq L$ be the clip duration and $L_c=\lceil d_c\rceil$.
We include every interval on the integer-second grid and the no-event
answer,
\begin{equation}
\mathcal{A}_c=\{\varnothing\}\cup
\{(a,b)\mid a,b\in\mathbb{Z},\ 0\leq a<b\leq L_c\}.
\label{eq:candidates}
\end{equation}
Here, $\varnothing$ denotes the string \texttt{none}, and $(a,b)$
denotes \texttt{from a to b seconds}, covering $[a,b)$.
A full clip of integer length $L$ therefore has $1+L(L+1)/2$ answers,
which gives 529 candidates at $L=32$.
For a shorter clip, we score only observed frames.
The candidate strings depend only on the clip duration and are fixed
before VLM inference.

\subsection{Answer Likelihoods with Tree Attention}
\label{sec:distribution}
\label{sec:tree}

To compare these answers, we use the probability that the VLM assigns
to each complete string given the clip and question.
Let $z_{h,1},\ldots,z_{h,m_h}$ denote the tokens of candidate
$h\in\mathcal A_c$, including its end-of-answer token
$\langle\mathrm{eos}\rangle$.
Its log-likelihood is
\begin{equation}
\ell_c(h)=\sum_{j=1}^{m_h}
\log P_\theta(z_{h,j}\mid x_c,z_{h,<j}).
\label{eq:likelihood}
\end{equation}
Each token is scored in the context of the prompt and all preceding
answer tokens, so an interval's end time is evaluated conditional on
its start time.
Including the end-of-answer token also accounts for the probability
of ending the response at that point.
We use the complete log-likelihood without length normalization.

Evaluating every answer separately would repeat much of this
computation.
All candidates share the video and question, and many also share
answer prefixes.
For example, \texttt{from 1 to 2 seconds} and
\texttt{from 1 to 3 seconds} have the same context through
\texttt{from 1 to}.
Figure~\ref{fig:method}(b) shows how we reuse both the prompt and these
shared prefixes to compute Eq.~\ref{eq:likelihood}.

\paragraph{Prompt processing.}
The upper path processes $x_c$ with the frozen LM transformer.
This produces two outputs with distinct roles.
The prompt's attention keys and values form a K/V cache that every
candidate can attend to.
The last prompt hidden state supplies the probability distribution
for the first answer token through the original LM head and a
softmax over the vocabulary.
Each candidate reads the probability of its own first token from
this shared distribution.
Thus, interval answers share the probability of their initial token,
while \texttt{none} uses a different entry in the same distribution.

\paragraph{Shared tree evaluation.}
To obtain the remaining token probabilities, we tokenize the candidate
answers and merge their common prefixes into a tree.
Each path from the prompt to a leaf represents one complete answer,
including its end-of-answer token.
In Figure~\ref{fig:method}(b), the path through \texttt{from 1 to}
branches into alternative end times.
The shared prefix is processed once for all of these alternatives.

The lower LM transformer evaluates the tree with the cached prompt
using tree attention~\cite{cai2024medusa}.
Each node attends to the prompt, its ancestors, and itself.
The mask in Figure~\ref{fig:method}(b) shows this rule for the expanded
branch: the end-time nodes \texttt{2} and \texttt{3} both see
\texttt{from 1 to}, but neither sees the other.
Token positions follow their depth in the tree, so each branch retains
the context and positions of its corresponding answer.
This allows all branches to be evaluated in one tree forward pass
after prompt processing.

The same LM head converts the resulting hidden states into
next-token distributions.
A node's state scores its child token, just as the last prompt state
scores the first answer token.
For example, the state after \texttt{from 1 to} scores the next
end-time token.
We then add the first-token log-probability from the upper path to
the subsequent-token log-probabilities from the tree, including the
end-of-answer term, to obtain Eq.~\ref{eq:likelihood}.
Both paths use the same frozen LM transformer and LM head.
No auxiliary model or additional prediction head is introduced.
Tree and separate evaluations agree within $10^{-4}$ in log-likelihood
across all candidates in twelve measured clips
(Supplementary Sec.~\ref{sec:supp_implementation}).

\subsection{Framewise Answer Marginalization}
\label{sec:coverage}

The shared evaluation gives a likelihood for every candidate answer.
Because the VLM can also assign probability to strings outside
$\mathcal A_c$, these likelihoods need not sum to one.
We normalize them over our candidate set to obtain an answer
distribution,
\begin{equation}
p_c(h)=\frac{\exp\ell_c(h)}
{\sum_{h'\in\mathcal{A}_c}\exp\ell_c(h')}.
\label{eq:posterior}
\end{equation}
Unlike the token softmax, this normalization compares complete answers.
A high probability for \texttt{none} therefore reduces the total
probability assigned to event intervals.

We convert this answer distribution into a framewise score by adding
the probabilities of all intervals that cover the frame.
For example, suppose $[12,20)$, $[10,22)$, and $[14,24)$ have
probabilities 0.4, 0.3, and 0.2, while \texttt{none} has probability 0.1.
Their combined score is 0.9 at 16 seconds and 0.3 at 11 seconds.
Selecting only the most likely interval would discard support for the
earlier frame.
For time $u$ relative to the clip start, the resulting
\emph{posterior coverage} is
\begin{equation}
s_c(u)=\sum_{(a,b)\in\mathcal{A}_c\setminus\{\varnothing\}}
p_c(a,b)\,\mathbf{1}\{a\leq u<b\}.
\label{eq:coverage}
\end{equation}
The no-event answer contributes zero coverage, so $s_c(u)$ lies in
$[0,1]$.
It is the probability that an answer drawn from the candidate
distribution specifies an interval containing the frame.

A frame can appear in several overlapping clips, each providing a
different temporal context.
Let $o_c$ be the start of clip $c$ and $\mathcal C(t)$ the clips
covering video time $t$.
We combine these contexts by averaging their coverage scores,
\begin{equation}
S(t)=\frac{1}{|\mathcal{C}(t)|}
\sum_{c\in\mathcal{C}(t)}s_c(t-o_c).
\label{eq:overlap}
\end{equation}
This average is our final framewise score, with no further temporal
postprocessing.

\section{Experimental Results}
\label{sec:experiments}

\begin{table*}[!t]
\centering
\caption{Frame-level detection (\%). Bold and underline mark the best and second-best reproduced results. MSAD $N$ denotes the test-set size.}
\label{tab:vad_comparison}
\small
\setlength{\tabcolsep}{3pt}
\renewcommand{\arraystretch}{1.06}
\begin{tabular}{@{}lccrrrrcrr@{}}
\toprule
\multirow{2}{*}{Method}
& \multirow{2}{*}{\shortstack{Zero-\\shot}}
& \multirow{2}{*}{\shortstack{Training-\\free}}
& \multicolumn{2}{c}{UCF-Crime (290)}
& \multicolumn{2}{c}{XD-Violence (800)}
& \multicolumn{3}{c}{MSAD} \\
\cmidrule(lr){4-5}\cmidrule(lr){6-7}\cmidrule(l){8-10}
& & & AUROC & AP & AUROC & AP & $N$ & AUROC & AP \\
\midrule
\multicolumn{10}{@{}l}{\textit{Reported results}} \\
\citet{sultani2018real}
& \xmark & \xmark & 77.92 & -- & -- & 73.20 & -- & -- & -- \\
GODS~\cite{wang2019gods}
& \xmark & \xmark & 70.46 & -- & 61.56 & -- & -- & -- & -- \\
RTFM~\cite{tian2021weakly}
& \xmark & \xmark & 83.31 & -- & -- & 77.81 & 240 & 86.70 & 66.30 \\
CLIP-TSA~\cite{joo2023clip}
& \xmark & \xmark & 87.58 & -- & -- & 82.19 & -- & -- & -- \\

MGFN~\cite{chen2023mgfn}
& \xmark & \xmark & 86.98 & -- & -- & 80.11 & 240 & 85.00 & 63.50 \\
FDPN~\cite{song2025anomaly}
& \xmark & \xmark & 88.03 & -- & -- & -- & -- & -- & -- \\
STPrompt~\cite{wu2024weakly}
& \xmark & \xmark & 88.08 & -- & -- & -- & -- & -- & -- \\
Holmes-VAU~\cite{zhang2025holmes}
& \xmark & \xmark & 88.96 & -- & -- & 87.68 & -- & -- & -- \\
VERA~\cite{ye2025vera}
& \xmark & \cmark & 86.55 & -- & 88.26 & 70.54 & -- & -- & -- \\
\addlinespace[2pt]

UR-DMU (ZS)~\cite{zhou2023dual,lin2026unified}
& \cmark & \cmark & -- & -- & -- & -- & 360 & 74.30 & 53.40 \\
CLIP~\cite{radford2021learning}
& \cmark & \cmark & 53.16 & -- & 38.21 & 17.83 & -- & -- & -- \\
LLaVA-1.5~\cite{liu2024improved}
& \cmark & \cmark & 72.84 & -- & 79.62 & 50.26 & -- & -- & -- \\
LAVAD~\cite{zanella2024harnessing}
& \cmark & \cmark & 80.28 & -- & 85.36 & 62.01 & -- & -- & -- \\
CoReVAD~\cite{lim2026corevad}
& \cmark & \cmark & 82.51 & -- & 91.44 & 70.94 & -- & -- & -- \\
URF-HVAA (fixed $m$)~\cite{lin2026unified}
& \cmark & \cmark & 84.28 & -- & 91.34 & 68.07 & 360 & 85.90 & 76.40 \\
URF-HVAA (adaptive $\tilde{m}_V$)~\cite{lin2026unified}
& \cmark & \cmark & 84.08 & -- & 91.23 & 68.03 & 360 & 86.00 & 75.90 \\
EventVAD~\cite{shao2025eventvad}
& \cmark & \cmark & 82.03 & -- & 87.51 & 64.04 & -- & -- & -- \\
VADTree~\cite{li2026vadtree}
& \cmark & \cmark & 84.74 & -- & 90.44 & 67.82 & 240 & 89.32 & 71.41 \\
Prob-VAD~\cite{song2026vlm}
& \cmark & \cmark & 85.26 & 40.87 & 91.40 & 70.25 & -- & -- & -- \\
PRISM~\cite{chenprism}
& \cmark & \cmark & 88.85 & -- & 93.42 & 77.48 & 240 & 91.84 & 75.48 \\
\midrule
\multicolumn{10}{@{}l}{\textit{Reproduced results}} \\
LAVAD~\cite{zanella2024harnessing}
& \cmark & \cmark & 80.29 & 27.17 & 85.37 & 61.92 & 360 & 79.26 & 65.22 \\
CoReVAD~\cite{lim2026corevad}
& \cmark & \cmark & 82.51 & 25.57 & 91.44 & 70.94 & 360 & 82.50 & 66.20 \\
URF-HVAA~\cite{lin2026unified}
& \cmark & \cmark & 84.36 & 36.13 & 91.33 & 67.95 & 360 & 86.04 & 76.53 \\
VADTree~\cite{li2026vadtree}
& \cmark & \cmark & 84.75 & \textbf{42.06} & 90.46 & 67.83 & 360 & 84.14 & 73.28 \\
PRISM~\cite{chenprism}
& \cmark & \cmark & \textbf{88.01} & 35.28 & \textbf{93.12} & \underline{76.18} & 360 & \underline{87.89} & \underline{78.69} \\
\methodname{} (ours)
& \cmark & \cmark & \underline{86.85} & \underline{38.43} & \underline{92.20} & \textbf{76.59} & 360 & \textbf{91.17} & \textbf{82.94} \\
\bottomrule
\end{tabular}
\end{table*}

\subsection{Experimental Setup}
\label{sec:setup}

\paragraph{Datasets and metrics.}
We evaluate all 290 UCF-Crime test videos~\cite{sultani2018real}, all 360
MSAD Protocol~(i) test videos~\cite{zhu2024advancing}, and all 800
XD-Violence test videos~\cite{wu2020not}.
MSAD360 contains 120 normal and 240 anomalous videos.
We compute AUROC and average precision (AP) over the original video
frames, with AUROC primary on UCF-Crime and MSAD and AP primary on
XD-Violence. All detection metrics are percentages.
For videos containing both normal and anomalous frames, Macro-AUROC
averages per-video AUROC with equal weight~\cite{song2026look}.

\paragraph{Comparison protocol.}
We compare LAVAD, CoReVAD, URF-HVAA, VADTree, PRISM, and \methodname{}
on the same test sets and annotations.
We use released predictions where available and otherwise run the
official pipelines, retaining each method's final postprocessing.
Table~\ref{tab:vad_comparison} separates these results from reported values.
LAVAD and CoReVAD use their UCF-Crime settings on MSAD.
Supplementary Sec.~\ref{sec:supp_baselines} details these adaptations
and the use of released CoReVAD outputs.
Training-free denotes no VAD parameter updates.
Zero-shot denotes no VAD training labels, including for prompt selection.

\paragraph{Implementation.}
We use Qwen3-VL-8B-Instruct~\cite{bai2025qwen3} with $448\times448$ RGB
frames and FP32 inference with TF32 disabled.
The clip construction, prompt, candidate set, and readout are fixed across
datasets. All model parameters remain frozen.
Results use the raw scores of Equation~\ref{eq:overlap}, with smoothing
controls in Supplementary Sec.~\ref{sec:supp_readout}.

\paragraph{Multiple temporal annotations.}
To account for disagreement about event boundaries, we also evaluate
with four annotations per video using the official Prob-AUC and Prob-AP
code of \citet{liu2025rethinking}.
These metrics replace each binary label with the mean of its four
annotations and normalize curve areas by their attainable worst and best
values.
We evaluate UCF290, the official UCF251 subset, and MSAD-WS240.
The last is the reannotated Protocol~(ii) cohort of 120 normal and 120
anomalous videos, distinct from MSAD360.

\begin{table*}[t]
\centering
\caption{Detection with four temporal annotations per video (\%).}
\label{tab:annotations}
\small
\setlength{\tabcolsep}{4pt}
\begin{tabular}{lrrrrrr}
\toprule
 & \multicolumn{2}{c}{UCF290} & \multicolumn{2}{c}{UCF251} & \multicolumn{2}{c}{MSAD-WS240} \\
\cmidrule(lr){2-3} \cmidrule(lr){4-5} \cmidrule(lr){6-7}
\shortstack{Method} & \shortstack{Prob-AUC} & \shortstack{Prob-AP} & \shortstack{Prob-AUC} & \shortstack{Prob-AP} & \shortstack{Prob-AUC} & \shortstack{Prob-AP} \\
\midrule
LAVAD & 78.90 & 34.19 & 84.72 & 44.54 & 87.28 & 54.26 \\
CoReVAD & 84.02 & 39.11 & 88.39 & 43.69 & 88.72 & 55.91 \\
URF-HVAA & 83.26 & 44.63 & 89.21 & 48.96 & 91.21 & 67.39 \\
VADTree & 85.16 & 52.22 & 89.53 & 55.45 & 89.42 & 60.78 \\
PRISM & 88.85 & 52.40 & 91.97 & 55.11 & 90.60 & 65.54 \\
\midrule
\methodname{} (ours) & \textbf{89.56} & \textbf{60.40} & \textbf{92.78} & \textbf{66.13} & \textbf{93.34} & \textbf{78.62} \\
\bottomrule
\end{tabular}
\end{table*}

\begin{table*}[t]
\centering
\caption{
Video processing cost with decoding. Times: mean $\pm$ standard deviation of three repetition averages over six videos per dataset.
}
\label{tab:cost}
\small
\setlength{\tabcolsep}{4pt}
\begin{tabular}{@{}lrrrrrr@{}}
\toprule
& \multicolumn{3}{c}{UCF-Crime} & \multicolumn{3}{c}{MSAD} \\
\cmidrule(lr){2-4}\cmidrule(l){5-7}
Method & Time (s/video) & Time / duration & TFLOPs/video
& Time (s/video) & Time / duration & TFLOPs/video \\
\midrule
LAVAD & $319.023\pm2.293$ & $4.0637\pm0.0292$ & 18,443.0 & $203.479\pm5.234$ & $9.9058\pm0.2548$ & 4,820.1 \\
CoReVAD & $48.225\pm0.146$ & $0.6143\pm0.0019$ & 3,541.9 & $20.265\pm0.130$ & $0.9865\pm0.0063$ & 932.5 \\
URF-HVAA & $137.193\pm1.120$ & $1.7476\pm0.0143$ & 3,406.7 & $143.039\pm5.882$ & $6.9635\pm0.2863$ & 8,353.2 \\
VADTree & $163.114\pm1.863$ & $2.0777\pm0.0237$ & 5,414.8 & $92.904\pm1.221$ & $4.5228\pm0.0594$ & 2,282.4 \\
PRISM & $222.766\pm2.512$ & $2.8376\pm0.0320$ & 4,570.2 & $128.759\pm2.868$ & $6.2683\pm0.1396$ & 1,775.0 \\
\methodname{} (ours) & $\boldsymbol{14.312\pm0.045}$ & $\boldsymbol{0.1823\pm0.0006}$ & \textbf{424.5} & $\boldsymbol{3.368\pm0.009}$ & $\boldsymbol{0.1640\pm0.0005}$ & \textbf{81.5} \\
\bottomrule
\end{tabular}
\end{table*}

\subsection{Comparison with Existing Methods}
\label{sec:comparison}

Table~\ref{tab:vad_comparison} compares our single-VLM detector with
the training-free pipelines. On MSAD360, \methodname{} reaches 91.17\% AUROC and
82.94\% AP, leading the compared methods in both metrics.
These results exceed PRISM, the strongest external baseline on this
cohort, by 3.29 AUROC points and 4.26 AP points.

The same configuration also performs well on the other datasets,
although the ordering of methods depends on the metric.
On XD-Violence, \methodname{} obtains the highest AP at 76.59\%,
0.41 points above PRISM, while PRISM has the higher AUROC at 93.12\%
compared with 92.20\%.
On UCF-Crime, \methodname{} ranks second in AUROC at 86.85\%, behind
PRISM's 88.01\%, and its 38.43\% AP is below VADTree's leading 42.06\%.

Event boundaries can admit several reasonable annotations, so we also
compare the same predictions under the four-annotation evaluation
(Table~\ref{tab:annotations}).
\methodname{} leads in both Prob-AUC and Prob-AP on UCF290, UCF251,
and MSAD-WS240. Its Prob-AP gains over the strongest external results
are 8.00, 10.68, and 11.23 points, respectively.
The UCF290 comparison is particularly informative because the video
set is unchanged: \methodname{} ranks above PRISM in Prob-AUC, whereas
PRISM ranks above \methodname{} in native-annotation AUROC.
The ranking therefore depends in part on how evaluation represents
agreement about an event's extent.

\begin{figure}[t]
\centering
\includegraphics[width=\linewidth]{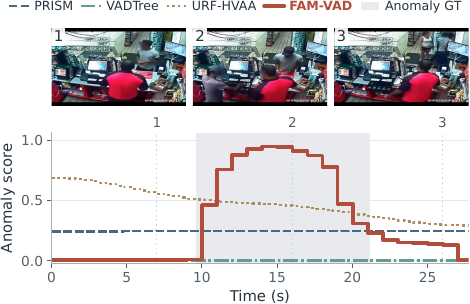}
\caption{
Temporal anomaly scores on MSAD (Robbery 22).
Gray shading marks the annotated event. Numbers link the frames to their positions on the time axis.
}
\label{fig:qualitative}
\end{figure}

Figure~\ref{fig:qualitative} shows a robbery example from MSAD.
\methodname{} rises during the annotated event and falls afterward,
while the compared methods show less separation between the event
and surrounding activity.

\subsection{Computational Efficiency}
\label{sec:efficiency}

Using the full answer distribution is practical only if its evaluation
cost remains small relative to processing the video.
With Qwen3-VL-8B, we first measure the computation saved by sharing
candidate prefixes.
On twelve clips, evaluating the same candidates separately and
sequentially with the same model and prompt cache takes 19.642 seconds
per clip. Tree evaluation reduces this to 0.677 seconds, including tree
construction, for a $29.0\times$ speedup in candidate scoring.
Because both methods also encode the video and process the prompt,
the speedup in complete clip inference is $7.4\times$.
This reduction retains every answer used by the readout.

We then compare complete pipelines on six videos per dataset, including
video decoding, with three repetitions on RTX PRO 6000 Blackwell GPUs
(Table~\ref{tab:cost}).
\methodname{} takes 14.312 seconds per UCF-Crime video and 3.368 seconds
per MSAD video, corresponding to 0.182 and 0.164 times their source
duration. It is $3.4\times$ and $6.0\times$ faster than CoReVAD, the
fastest external baseline on these videos.
The arithmetic cost follows the same pattern: \methodname{} uses
424.5 and 81.5 TFLOPs per video, while the lowest-cost external methods
use $8.0\times$ and $11.4\times$ as many operations, respectively.
Supplementary Sec.~\ref{sec:supp_cost} gives the video selection,
measurement conditions, and stage times.

\section{Analysis}
\label{sec:analysis}

\subsection{Which Parts of the Readout Matter?}
\label{sec:ablation}

To isolate the value of combining temporal answers, we hold the VLM,
prompt, sampled frames, and candidate likelihoods fixed and change only
the readout (Table~\ref{tab:readout}).

\begin{table}[t]
\centering
\caption{
Combining interval answers improves detection (\%).
All readouts use Qwen3-VL-8B and the same candidate likelihoods without smoothing.
}
\label{tab:readout}
\small
\setlength{\tabcolsep}{4pt}
\begin{tabular*}{\columnwidth}{@{\extracolsep{\fill}}lccc@{}}
\toprule
& UCF-Crime & XD & MSAD \\
\cmidrule(lr){2-2}\cmidrule(lr){3-3}\cmidrule(l){4-4}
Readout & AUROC & AP & AUROC \\
\midrule
Single MAP answer & 75.60 & 62.74 & 80.86 \\
Soft MAP interval & 78.02 & 70.57 & 85.35 \\
Top-5 coverage & 81.84 & 72.55 & 88.88 \\
Top-10 coverage & 85.85 & 74.93 & 90.64 \\
Clip probability & 85.83 & 64.49 & 84.98 \\
First-clip coverage & 86.13 & 74.67 & 90.56 \\
\midrule
\methodname{} (ours) & \textbf{86.85} & \textbf{76.59} & \textbf{91.17} \\
\bottomrule
\end{tabular*}
\end{table}

\begin{table}[t]
\centering
\caption{Within-video frame ranking, measured by Macro-AUROC (\%). Predictions match Table~\ref{tab:vad_comparison}.}
\label{tab:within_video}
\small
\setlength{\tabcolsep}{4pt}
\begin{tabular*}{\columnwidth}{@{\extracolsep{\fill}}lccc@{}}
\toprule
Method & UCF-Crime & XD & MSAD \\
\midrule
LAVAD & 57.88 & 59.50 & 53.53 \\
CoReVAD & 68.55 & 72.93 & 74.96 \\
URF-HVAA & 72.49 & 76.05 & 63.20 \\
VADTree & 63.66 & 73.36 & 66.90 \\
PRISM & 75.38 & 72.85 & 68.90 \\
\midrule
\methodname{} (ours) & \textbf{77.69} & \textbf{78.43} & \textbf{84.50} \\
\bottomrule
\end{tabular*}
\end{table}

\paragraph{Retaining the answer distribution.}
We begin with a single-answer control that selects the maximum a
posteriori (MAP) answer and averages its binary coverage across
overlapping clips.
Marginalization improves AUROC over this control by 11.25 points on
UCF-Crime, 10.31 on MSAD, and 5.80 on XD-Violence, with AP also higher
on all three datasets.
However, a binary interval discards both alternative boundaries and
the model's confidence that an event occurred.
To distinguish these effects, the soft MAP control preserves event
confidence by weighting the most likely event interval with
$1-p_c(\varnothing)$.
Its raw scores improve on binary MAP but remain below marginalization.

A single interval also has abrupt boundaries, which temporal smoothing
could soften without retaining other answers.
We therefore give soft MAP the best AUROC obtained across smoothing
offsets of 2, 4, and 8 seconds on each dataset.
Without smoothing, \methodname{} still gains 3.53, 2.18, and 2.81 AUROC
points on UCF-Crime, MSAD, and XD-Violence, respectively
(Supplementary Sec.~\ref{sec:supp_readout}).
The advantage over a single answer persists when that answer retains
event confidence and receives temporal smoothing.

Keeping several answers recovers alternatives that soft MAP omits.
Top-$k$ coverage retains and renormalizes the $k$ most likely answers,
then computes frame scores without smoothing.
Performance increases from top-5 to top-10 on all three datasets, and
using the full set improves UCF-Crime and MSAD AUROC by a further 1.00
and 0.53 points and XD-Violence AP by 1.66 points.
The most-likelihood answers capture much of the useful information,
but answers outside the top ten still improve temporal scores.

\paragraph{Preserving temporal location.}
The preceding controls retain interval locations while varying how
many answers contribute.
A complementary control keeps the confidence $1-p_c(\varnothing)$
but assigns it to every frame in the clip before overlap averaging.
Posterior coverage improves AUROC over this clip-level score by 1.02,
6.19, and 2.61 points on UCF-Crime, MSAD, and XD-Violence.
Macro-AUROC increases by 9.28, 32.47, and 19.67 points, showing that the
interval locations improve the ranking of frames within individual
videos as well as across the dataset.
\methodname{} also has the highest Macro-AUROC among the external
comparisons on all three datasets (Table~\ref{tab:within_video}).

\paragraph{Combining overlapping clips.}
All controls above average scores across overlapping clips, so this
aggregation does not explain their differences.
To measure its own contribution, we compare coverage from all clips
with coverage from only the first clip available at each frame.
Using all clips adds 0.72, 0.62, and 1.40 AUROC points on UCF-Crime,
MSAD, and XD-Violence, respectively.
Different clip contexts thus provide a further gain after the answers
within each clip have been combined.

\begin{table}[t]
\centering
\caption{
Clip length analysis with Qwen3-VL-8B. 
Time (s/video) includes decoding and averages six videos per dataset.
}
\label{tab:clip_length}
\small
\setlength{\tabcolsep}{2.5pt}
\begin{tabular*}{\columnwidth}{@{\extracolsep{\fill}}lrrrrrr@{}}
\toprule
& \multicolumn{3}{c}{UCF-Crime} & \multicolumn{3}{c}{MSAD} \\
\cmidrule(lr){2-4}\cmidrule(l){5-7}
$L$ (s) & AUROC & AP & Time & AUROC & AP & Time \\
\midrule
2 & 83.26 & 28.93 & 19.83 & 87.98 & 74.09 & 5.54 \\
4 & 83.21 & 33.17 & 14.66 & 87.43 & 76.46 & 4.20 \\
8 & 84.55 & 33.90 & 12.72 & 89.19 & 79.25 & 3.62 \\
16 & 85.66 & 35.33 & \textbf{12.12} & 90.21 & 80.84 & \textbf{3.32} \\
\textbf{32} (main) & 86.85 & \textbf{38.43} & 14.31 & 91.17 & 82.94 & 3.37 \\
64 & \textbf{86.92} & 37.82 & 19.70 & \textbf{91.36} & \textbf{84.39} & 6.96 \\
\bottomrule
\end{tabular*}
\end{table}

\subsection{Clip Length}
\label{sec:clip_length}
The readout combines within-clip evidence, so its temporal context
depends on clip length.
We vary $L$ from 2 to 64 seconds, using $L$ sampled frames and stride
$L/2$ (Table~\ref{tab:clip_length}).
AUROC rises from $L=4$ to $L=32$ on both datasets.
Compared with the fastest setting, $L=16$, $L=32$ gains 1.19 and 0.96
AUROC points for 2.19 and 0.05 additional seconds per video on
UCF-Crime and MSAD.
At $L=64$, processing time rises from 14.31 to 19.70 seconds on
UCF-Crime and from 3.37 to 6.96 seconds on MSAD, but AUROC gains
are only 0.08 and 0.18 points.
AP falls by 0.60 points on UCF-Crime and rises by 1.45 on MSAD.
We use $L=32$ for all main comparisons.

For videos shorter than $L$, increasing $L$ also increases sampling
density.
Only 43.8\% of UCF-Crime videos and 2.8\% of MSAD videos exceed
64 seconds, so many videos are sampled more densely at $L=64$ rather
than providing a full 64 seconds of context.
For videos shorter than 32 seconds, comprising 21.7\% and 91.4\% of
these datasets, the frame count doubles with no change in context.
In particular, the MSAD comparison mainly tests increased sampling
density on the same observed event.

\subsection{Candidate Structure and Resolution}
\label{sec:prior}

Changing clip length can also change the number of candidate intervals.
Even before the VLM scores them, more intervals cover the middle of a
clip than its edges. This structure creates a positional preference
that could contribute to the coverage score.
At the default $L=32$, assigning equal likelihood to every answer gives
54.05\%, 56.97\%, and 52.47\% AUROC on UCF-Crime, MSAD, and
XD-Violence, well below \methodname{}.
The VLM instead concentrates probability on particular answers: on
clips with annotated events, the median top-ten mass is 0.910, 0.988,
and 0.934. The candidate geometry alone therefore does not account for
the observed detection performance.

The balance between event and no-event answers could also affect the
result because the set contains many intervals but only one
\texttt{none} answer.
Using the same saved likelihoods, we multiply the likelihood of
\texttt{none} by a constant and renormalize the distribution.
Multipliers of $0.25$, $1$, $4$, and $528$ change AUROC by at most
0.83 points across the three datasets.
We then restrict interval endpoints to coarser grids to test the effect
of temporal resolution.
A two-second grid changes AUROC by at most 0.61 points, whereas a
four-second grid lowers MSAD AUROC by 2.50 points.
The results are thus less sensitive to the tested no-event weights than
to removing fine temporal boundaries
(Supplementary Sec.~\ref{sec:supp_prior}).

\subsection{Backbone Transfer}
\label{sec:backbones}

\begin{table}[t]
\centering
\caption{Backbone transfer (\%) with a fixed candidate set and scoring rule. All backbones remain frozen.}
\label{tab:backbones}
\small
\setlength{\tabcolsep}{4pt}
\begin{tabular}{@{}lrrr@{}}
\toprule
Backbone & \shortstack{UCF\\AUROC} & \shortstack{MSAD\\AUROC} & \shortstack{XD\\AP} \\
\midrule
Qwen2.5-VL-7B & \textbf{88.13} & 86.09 & 66.59 \\
Qwen3-VL-2B & 87.00 & 85.84 & 64.49 \\
Qwen3-VL-8B (main) & 86.85 & 91.17 & \textbf{76.59} \\
Qwen3.5-9B & 85.51 & \textbf{92.85} & 74.14 \\
InternVL3.5-8B & 79.13 & 84.57 & 73.55 \\
\bottomrule
\end{tabular}
\end{table}

We evaluate five frozen backbones with the same answer format,
marginalization rule, clip sampling, and question, without temporal
postprocessing (Table~\ref{tab:backbones}).
The best backbone varies by dataset.
Qwen2.5-VL-7B~\cite{bai2025qwen25vltechnicalreport} achieves
88.13\% AUROC on UCF-Crime, 1.28 points above the main Qwen3-VL-8B model.
On MSAD, Qwen3.5-9B~\cite{qwen2026qwen35} achieves 92.85\% AUROC
and 87.59\% AP, gains of 1.68 and 4.65 points over the main model.
Qwen3-VL-8B retains the highest XD-Violence AP at 76.59\%.
These gains require only a backbone change, not a scoring-rule change.
Qwen3.5 also improves Macro-AUROC by 5.15--6.02 points over the main
model on all three datasets, indicating better within-video frame
ranking. Yet its lower UCF-Crime AUROC and XD-Violence AP show that
better within-video ranking does not imply higher primary metrics.
Supplementary Sec.~\ref{sec:supp_backbones} provides full transfer results.
We retain Qwen3-VL-8B for the main accuracy and cost comparisons.

The readout's benefit depends on the temporal evidence in the model's
answers. On UCF-Crime, InternVL3.5-8B~\cite{internvl2025} achieves
85.19\% AUROC with clip probability, 6.06 points above posterior
coverage. In contrast, coverage outperforms clip probability for
both Qwen3-VL sizes on UCF-Crime and MSAD.

\subsection{Limitations}
\label{sec:limitations}
As the InternVL comparison shows, marginalization depends on temporal
evidence from the frozen VLM. It remains unclear which answer-distribution
properties predict gains over clip-level confidence.
The answer format also limits each candidate to one contiguous
interval with integer-second endpoints. The distribution can support
different boundaries, but a single candidate cannot describe disjoint
events or subsecond boundaries, and representing them would enlarge
the answer set and its evaluation cost.

\section{Conclusion}
\label{sec:conclusion}

\methodname{} obtains framewise anomaly scores by combining a frozen
VLM's likelihoods over temporal intervals.
The time axis specifies the answers, and tree attention makes the full
distribution practical to evaluate.
Across three datasets, this readout improves on selecting a single
answer with Qwen3-VL-8B.
Together with the measured reduction in processing time, these results
show that one pretrained VLM can provide both event confidence and
temporal location without auxiliary models or further training.

\clearpage

\section{LLM Usage Statement}

We used ChatGPT and Codex (OpenAI) to refine author-written text, generate portions of the implementation code, and assist in refining experimental procedures and analyses. 
All AI-generated code was reviewed and revised by the authors. 
No generative AI tools were used for figures, data creation or annotation, or the formulation of research ideas, hypotheses, claims, and conclusions. 
The authors verified the final manuscript and experimental results.

{\small
\bibliographystyle{ieeenat_fullname}
\bibliography{main}
}

\clearpage
\setcounter{page}{1}
\maketitlesupplementary
\raggedbottom

\section{Experimental Settings}
\label{sec:supp_implementation}

\subsection{\methodname{}}
\paragraph{Video input and prompt.}
We divide each clip into 32 equal time bins, select the RGB frame nearest
each bin center, and give its timestamp relative to the clip start.
A full 32-second clip has one bin per second. Shorter clips have narrower bins.
We use the same question across datasets and backbones.
In the prompt, ``video'' refers to the input clip.
\begin{quote}\small
An anomalous event is an unusual harmful action or an ongoing dangerous state.
Ordinary walking, shopping, gathering, and normal traffic are not anomalous events.
Count a continuing event, such as an active fire, even without a new action.
Evidence that an event happened earlier is not sufficient by itself.

The timestamps are seconds relative to the video start.
Give the start and end time of the anomalous event in this video in whole seconds,
as ``from X to Y seconds''.
If no anomalous event occurs, answer ``none''.
\end{quote}

\paragraph{Backbone inputs.}
The transfer experiments use the same sampled frames and candidate answers.
Qwen2.5-VL receives the frames as one video with a frame rate derived
from their timestamps. Qwen3.5 scores the prefix tree in depth-first order
with thinking disabled.

\paragraph{Complete candidate answers.}
For $L_c=\lceil d_c\rceil$, the answer set contains \texttt{none} and
\texttt{from a to b seconds} for every integer $0\leq a<b\leq L_c$.
Each answer ends with an end-of-turn token. Its probability comes from
the hidden state at the preceding position. We normalize the complete-answer likelihoods
over the candidate set without adjusting for answer length or fitting a temperature.
For a full 32-second clip, the set has 529 answers and the Qwen3-VL-8B
tokenizer gives 1,758 prefix-tree nodes.

\paragraph{Tree attention.}
The last prompt state gives the first-token probabilities.
For subsequent tokens, each tree node attends to the cached prompt,
its ancestors, and itself. A node at depth $j$ has position $r+1+j$,
where $r$ is the last prompt position and the first answer token has
depth zero. Each path thus has the same context and token positions
as its answer evaluated separately.
The largest absolute difference in answer log-likelihood between the two
evaluations was $9.7\times10^{-5}$ on the Qwen3-VL-8B timing clips and
$5.7\times10^{-5}$ in the Qwen3-VL-2B transfer checks.

\subsection{Baseline Methods}
\label{sec:supp_baselines}

CoReVAD on UCF-Crime and XD-Violence uses released language responses
followed by the official scoring procedure.
For MSAD, we run the complete LAVAD and CoReVAD pipelines with their
official UCF-Crime settings because neither repository provides an MSAD configuration.

\section{Qualitative Results}
\label{sec:supp_qualitative}

\begin{figure*}[!ht]
\centering
\includegraphics[width=\textwidth]{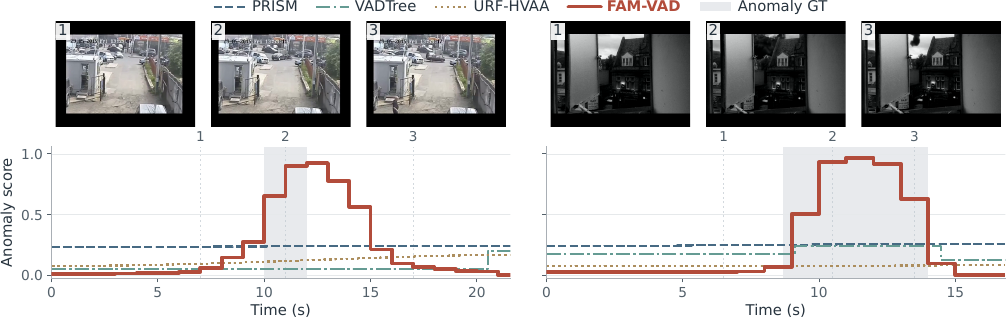}
\caption{Framewise anomaly scores on UCF-Crime for a traffic accident (left)
and an explosion (right). Numbers link each frame to its time on the curve.
Gray shading marks the annotated event.}
\label{fig:supp_qualitative}
\end{figure*}

Figure~\ref{fig:supp_qualitative} shows two UCF-Crime videos.
In the traffic accident, the \methodname{} score rises before the
annotated interval and remains elevated briefly afterward.
For the explosion, the rise and fall align more closely with the
annotated boundaries. The baseline scores vary little during either event.

\section{Readout Controls and Smoothing}
\label{sec:supp_readout}

All readouts use the same candidate likelihoods and average scores
where clips overlap. Table~\ref{tab:supp_smoothing} compares their smoothed scores with the raw
scores from \methodname{}.
The single MAP readout selects the most likely answer, including
\texttt{none}. It scores a frame as one if the answer covers it and zero otherwise.
The soft MAP control instead selects the most likely nonempty interval
and multiplies its indicator by $1-p_c(\varnothing)$.
Thus it can assign a small event score even when \texttt{none} is the most
likely complete answer.
Top-$k$ coverage keeps the $k$ highest-probability answers, including
\texttt{none} if selected, renormalizes their probabilities, and sums the probabilities of the retained
intervals that cover each frame.

\paragraph{Smoothing rule.}
For a native-frame score sequence $S$, we compute
\begin{equation}
\widetilde S_\delta(t)=\tfrac14 S(t-\delta)
+\tfrac12 S(t)+\tfrac14 S(t+\delta).
\end{equation}
We linearly interpolate between frame timestamps and hold endpoint values
outside the video.
We test $\delta\in\{2,4,8\}$ seconds and select the offset separately
for each control, dataset, and metric.

\begin{table}[!ht]
\centering
\caption{Framewise detection with smoothed readout controls (\%).}
\label{tab:supp_smoothing}
\footnotesize
\setlength{\tabcolsep}{2pt}
\begin{tabular}{@{}lrrrrrr@{}}
\toprule
& \multicolumn{2}{c}{UCF-Crime} & \multicolumn{2}{c}{MSAD} & \multicolumn{2}{c}{XD-Violence} \\
\cmidrule(lr){2-3}\cmidrule(lr){4-5}\cmidrule(lr){6-7}
Readout & AUROC & AP & AUROC & AP & AUROC & AP \\
\midrule
Single MAP answer & 78.38 & 25.65 & 83.03 & 70.37 & 89.48 & 67.74 \\
Soft MAP interval & 83.32 & 35.41 & 88.99 & 82.83 & 89.39 & 72.18 \\
Top-5 coverage & 85.31 & 33.63 & 90.09 & 81.05 & 91.57 & 74.74 \\
Clip probability & 85.88 & 32.48 & 84.97 & 68.37 & 89.59 & 64.48 \\
\midrule
\methodname{} (raw) & \textbf{86.85} & \textbf{38.43} & \textbf{91.17} & \textbf{82.94} & \textbf{92.20} & \textbf{76.59} \\
\bottomrule
\end{tabular}
\end{table}

\methodname{} scores higher than every smoothed control on all three
datasets. Compared with soft MAP, it gains 3.53 AUROC points on UCF-Crime,
2.18 AUROC points on MSAD, and 4.41 AP points on XD-Violence.

\section{Candidate Structure and Sensitivity}
\label{sec:supp_prior}

More candidate intervals cover the middle of a clip than its edges.
To measure how much this alone contributes to detection, we keep the
default 32-second clips and give every candidate the same likelihood.

\paragraph{Uniform likelihoods.}
For a full clip of $L$ seconds, let $j$ be an integer with $0\leq j<L$.
At $j\leq u<j+1$, there are $(j+1)(L-j)$ intervals that cover $u$.
Equal likelihoods for all $1+L(L+1)/2$ answers therefore give
\begin{equation}
s_{\mathrm{uniform}}(u)=\frac{(j+1)(L-j)}{1+L(L+1)/2}.
\end{equation}
At $L=32$, this profile reaches about 0.514 near the center and 0.060
at either edge.
We apply the same overlap averaging as \methodname{} to evaluate this control.
On MSAD, this center preference alone gives 56.97\% AUROC.
Weighting the same intervals by their VLM likelihoods gives 91.17\%
(Table~\ref{tab:supp_prior}).

\paragraph{Weight of the no-event answer.}
The default readout uses the VLM likelihoods on a one-second grid.
We vary one part of this readout at a time (Table~\ref{tab:supp_prior}).
First, we multiply only the likelihood of \texttt{none} by 0.25, 4, or 528
and normalize over all answers. A larger multiplier assigns more probability
to the no-event answer. The largest value, 528, is the number of candidate
intervals in a full 32-second clip.

\paragraph{Interval duration.}
We next keep the probability of \texttt{none} fixed and change how the
remaining probability is distributed across intervals. For an interval
of duration $d=b-a$, we multiply its probability by $1/d$ to favor shorter
intervals or by $d$ to favor longer ones. We rescale the interval
probabilities to preserve their original sum.

\paragraph{Time grid.}
We also test grid spacings of two and four seconds. We retain \texttt{none}
and intervals whose endpoints lie on the coarser grid, allowing the final
clip endpoint $L_c$ as an end time. We then normalize over the retained
answers. A full 32-second clip has 137 answers on the two-second grid and
37 on the four-second grid.

\begin{table}[!ht]
\centering
\caption{AUROC (\%) for each change to the default readout.}
\label{tab:supp_prior}
\footnotesize
\setlength{\tabcolsep}{3pt}
\begin{tabular}{@{}lrrr@{}}
\toprule
Setting & UCF-Crime & MSAD & XD-Violence \\
\midrule
\methodname{} (default) & 86.85 & 91.17 & 92.20 \\
Uniform likelihoods & 54.05 & 56.97 & 52.47 \\
\midrule
\texttt{none} $\times\,0.25$ & 86.50 & 91.19 & 91.76 \\
\texttt{none} $\times\,4$ & 87.08 & 91.12 & 92.49 \\
\texttt{none} $\times\,528$ & 87.20 & 90.34 & 92.56 \\
\midrule
Shorter intervals ($1/d$) & 86.79 & 91.31 & 92.20 \\
Longer intervals ($d$) & 86.81 & 90.97 & 92.05 \\
\midrule
Two-second grid & 86.97 & 90.56 & 92.36 \\
Four-second grid & 86.71 & 88.67 & 92.00 \\
\bottomrule
\end{tabular}
\end{table}

Across the three datasets, changing the no-event weight shifts AUROC by
at most 0.83 points from the default. Favoring shorter or longer intervals
changes AUROC by at most 0.20 points. Coarsening the grid has the largest
effect on MSAD, where four-second spacing lowers AUROC by 2.50 points.

\paragraph{Concentration of answer probabilities.}
Table~\ref{tab:supp_concentration} compares clips from normal videos with clips that contain annotated anomalies.
In clips from normal videos, the model assigns nearly all probability to \texttt{none}.
In event clips, the ten most likely answers typically account for over 90\% of the probability.
The effective number of answers is $\exp[-\sum_h p_c(h)\log p_c(h)]$.

\begin{table}[!ht]
\centering
\caption{Concentration of answer probabilities. Probability statistics are medians within each clip group.}
\label{tab:supp_concentration}
\footnotesize
\setlength{\tabcolsep}{2pt}
\begin{tabular}{@{}lrrrrr@{}}
\toprule
& \multicolumn{2}{c}{Normal-video clips} & \multicolumn{3}{c}{Event clips} \\
\cmidrule(lr){2-3}\cmidrule(lr){4-6}
Dataset & Count & $p_c(\varnothing)$ & Count & \shortstack{Top-ten\\mass} & \shortstack{Effective\\answers} \\
\midrule
UCF-Crime & 1287 & 0.999997 & 382 & 0.910 & 7.85 \\
MSAD & 122 & 0.999999 & 296 & 0.988 & 3.45 \\
XD-Violence & 3137 & 0.999986 & 2248 & 0.934 & 6.47 \\
\bottomrule
\end{tabular}
\end{table}

\section{Backbone Transfer}
\label{sec:supp_backbones}

\paragraph{Additional transfer results.}
Compared with Qwen3-VL-8B, Qwen3.5-9B improves AUROC and AP on MSAD
and Macro-AUROC on all three datasets (Table~\ref{tab:supp_transfer}).
Qwen2.5-VL-7B achieves the highest UCF-Crime AUROC of the three, but its
57.15\% Macro-AUROC on MSAD indicates weaker frame ranking within videos.

\begin{table}[!ht]
\centering
\caption{Detection accuracy for three Qwen backbones (\%). Macro denotes Macro-AUROC.}
\label{tab:supp_transfer}
\small
\setlength{\tabcolsep}{4pt}
\begin{tabular}{@{}llrrr@{}}
\toprule
Dataset & Backbone & AUROC & AP & Macro \\
\midrule
UCF-Crime & Qwen3-VL-8B & 86.85 & 38.43 & 77.69 \\
 & Qwen2.5-VL-7B & 88.13 & 38.01 & 78.05 \\
 & Qwen3.5-9B & 85.51 & 38.72 & 83.69 \\
\midrule
MSAD & Qwen3-VL-8B & 91.17 & 82.94 & 84.50 \\
 & Qwen2.5-VL-7B & 86.09 & 73.19 & 57.15 \\
 & Qwen3.5-9B & 92.85 & 87.59 & 90.52 \\
\midrule
XD-Violence & Qwen3-VL-8B & 92.20 & 76.59 & 78.43 \\
 & Qwen2.5-VL-7B & 88.47 & 66.59 & 74.13 \\
 & Qwen3.5-9B & 90.71 & 74.14 & 83.58 \\
\bottomrule
\end{tabular}
\end{table}

\section{Whole-Video Timing Protocol}
\label{sec:supp_cost}

\paragraph{Video selection.}
We time six complete videos per dataset. Within the normal and anomalous
groups, we sort videos by duration and select the 20th, 50th, and 80th
percentiles, rounding each index down (Table~\ref{tab:supp_timing_videos}).
All methods use the same videos.

For MSAD, selection used the 120 anomalous videos in Protocol~(ii).
The selected videos fall at approximately the 17th, 47th, and 73rd percentiles of the
larger anomalous pool in Protocol~(i). Both protocols share the same
120 normal videos. Detection accuracy uses all 360 Protocol~(i) videos.

\begin{table}[!ht]
\centering
\caption{Videos used for whole-video timing.}
\label{tab:supp_timing_videos}
\footnotesize
\setlength{\tabcolsep}{1.2pt}
\begin{tabular}{@{}llrlr@{}}
\toprule
Dataset & Group & Percentile & Video & Seconds \\
\midrule
UCF-Crime & Normal & 20 & Normal\_Videos\_289 & 28.8 \\
UCF-Crime & Normal & 50 & Normal\_Videos\_882 & 55.1 \\
UCF-Crime & Normal & 80 & Normal\_Videos\_439 & 140.9 \\
UCF-Crime & Anomalous & 20 & Vandalism007 & 38.2 \\
UCF-Crime & Anomalous & 50 & Shooting028 & 63.3 \\
UCF-Crime & Anomalous & 80 & Shoplifting001 & 144.8 \\
\midrule
MSAD & Normal & 20 & MSAD\_normal\_testing\_119 & 24.9 \\
MSAD & Normal & 50 & MSAD\_normal\_testing\_11 & 25.0 \\
MSAD & Normal & 80 & MSAD\_normal\_testing\_35 & 30.0 \\
MSAD & Anomalous & 20 & People\_falling\_38 & 8.4 \\
MSAD & Anomalous & 50 & Object\_falling\_7 & 13.1 \\
MSAD & Anomalous & 80 & Vandalism\_4 & 21.8 \\
\bottomrule
\end{tabular}
\end{table}

\paragraph{Processing time.}
The processing time in Table~\ref{tab:cost} includes video decoding and
inference on an RTX PRO 6000 Blackwell GPU. For each dataset, we average
the time per video within each repetition and report the mean and sample
standard deviation across three repetitions. Time / duration is the total
processing time divided by the total video duration.

\paragraph{Arithmetic cost.}
We measure FLOPs in a separate pass over the same videos,
with one run per video and each method's original inference settings.
Table~\ref{tab:cost} reports the mean per video in units of $10^{12}$ operations.
The count includes matrix multiplications, convolutions, and attention,
with one multiply-add counted as two operations.
Attention counts use the full query-key dimensions without a causal-mask
discount for every method.
Elementwise operations, normalization, and image resizing are excluded.
Model initialization and warm-up are outside the count.
For methods that sample generated responses, the count reflects the
response lengths in this pass.

\paragraph{Stage costs.}
Table~\ref{tab:supp_stages} gives the mean time per stage after decoding.
We time each stage once per video and synchronize the GPU at stage boundaries.
Prompt processing accounts for the largest share of inference time on
both datasets.

\begin{table}[!ht]
\centering
\caption{Mean inference time by stage (s/video).}
\label{tab:supp_stages}
\small
\setlength{\tabcolsep}{5pt}
\begin{tabular}{@{}lrr@{}}
\toprule
Stage & UCF-Crime & MSAD \\
\midrule
Input processing & 0.469 & 0.096 \\
Visual encoding & 1.617 & 0.387 \\
Prompt processing & 7.831 & 1.873 \\
Candidate evaluation & 3.974 & 0.490 \\
Frame aggregation & 0.009 & 0.001 \\
\bottomrule
\end{tabular}
\end{table}

\paragraph{Tree versus separate candidate evaluation.}
We select the middle clip from each timing video.
The candidates follow the actual clip duration, giving 46 to 529 answers
per clip under the default $L=32$ setting.
Both methods process the same frames and question and reuse the
prompt cache when scoring answers.
We time each method three times per clip after decoding and alternate
their order. We average across clips within each repetition, then report
the mean and sample standard deviation across repetitions.
Table~\ref{tab:supp_tree_cost} separates candidate evaluation from complete
clip inference, which also includes input, visual, and prompt processing.
Candidate evaluation includes tree construction for the tree method.
Tree scoring is $29.0\times$ faster at this stage and $7.4\times$ faster
for complete clip inference.

\begin{table}[!ht]
\centering
\caption{Tree and separate evaluation of the same candidate answers (s/clip).}
\label{tab:supp_tree_cost}
\small
\setlength{\tabcolsep}{3pt}
\begin{tabular}{@{}lrr@{}}
\toprule
Evaluation & Candidate stage & Complete clip \\
\midrule
Separate & $19.642\pm0.077$ & $21.981\pm0.083$ \\
Tree & $0.677\pm0.007$ & $2.977\pm0.050$ \\
\bottomrule
\end{tabular}
\end{table}

\end{document}